\documentclass[journal]{IEEEtran}

\ifCLASSINFOpdf
\else
\usepackage[dvips]{graphicx}
\fi
\usepackage{url}

\usepackage{graphicx}
\usepackage{amsmath}
\usepackage{amssymb}
\usepackage{multirow}

\begin{document}
	
\title{More Statistics, Fewer Updates: Statistics-Driven Continual Detection of AI-Generated Images}

\author{Hao Wang, Zhangyi Shen, Dong Wang, Tong Qiao, Zhidong Zhao
	\thanks{This work was supported by the Zhejiang Provincial Natural Science Foundation of China (No.LQN25F020014; No.ZCLQN25F0204), the National Natural Science Foundation of China (No.62502136; No.62602164; No.62472135), the Zhejiang Province Key R\&D Project (No.2025C04002), the Zhejiang Provincial Key Laboratory for Sensitive Data Security Protection and Confidentiality Management (No.2024E10048), and the Sino-French Joint Laboratory for Digital Media Forensics of Zhejiang Province. \textit{(Corresponding authors: Tong Qiao; Zhidong Zhao)}}
	\thanks{Hao Wang, Zhangyi Shen, Dong Wang, Tong Qiao, and Zhidong Zhao are with the Zhejiang Provincial Key Laboratory for Sensitive Data Security Protection and Confidentiality Management, Hangzhou Dianzi University, Hangzhou 310018, China (e-mail: hwang@hdu.edu.cn; shenzhangyi@hdu.edu.cn; wangdong@hdu.edu.cn; tong.qiao@hdu.edu.cn; zhaozd@hdu.edu.cn).}
}

\markboth{IEEE Signal Processing Letters, Vol. XX, No. XX, 2026}
{Wang \MakeLowercase{\textit{et al.}}: More Statistics, Fewer Updates: Statistics-Driven Continual Detection of AI-Generated Images}
\maketitle

\begin{abstract}
	Continual detection of AI-generated images, which aims at absorbing emerging generators while retaining those already seen, has become a critical countermeasure against the misuse of generative models. However, prior studies usually adapt through per-task gradient updates, which cause order sensitivity and catastrophic forgetting while typically requiring costly optimization at every task, thereby hindering real-world deployment. To overcome these shortcomings, we propose a novel statistics-driven framework, i.e., Multilayer Order-robust STatistics (MOST), tailored for continual detection of AI-generated images. Specifically, we integrate frozen multilayer feature extraction, per-task statistic summaries, and closed-form classification into a unified framework, endowing the detector with the capability to absorb new generators without storing past images or overwriting earlier knowledge. Moreover, we elaborate a simple yet effective validation-gated low-rank adaptation that triggers gradient updates only when the frozen multilayer feature fails to handle the task. Extensive experiments on CDDB-Hard and a customized benchmark show that our approach achieves higher detection accuracy with milder forgetting and faster training speed than state-of-the-art methods.	
\end{abstract}


\IEEEpeerreviewmaketitle

\section{Introduction}
\IEEEPARstart{W}{ith} the proliferation of generative models, detecting AI-generated images has attracted ever-increasing attention in the multimedia forensics community. In realistic scenarios, a deployed detector must further absorb emerging generators continually, without sacrificing performance on previously encountered ones. Existing works can be roughly divided into several categories, i.e., parameter regularization or knowledge distillation (e.g., EWC~\cite{ewc}, LwF~\cite{lwf}), exemplar or latent replay (e.g., iCaRL~\cite{icarl}, LUCIR~\cite{lucir}, LRCIL~\cite{lrcil}), dynamic token expansion (e.g., DyTox~\cite{dytox}), and prompt- or adapter-based tuning with a largely frozen backbone (e.g., L2P~\cite{l2p}, S-liPrompts~\cite{sprompts}, MoP-CLIP~\cite{mopclip}, Prompt2Guard~\cite{p2g}, CP-Prompt~\cite{cpprompt}, HEDP~\cite{hedp}, BPG~\cite{bpg}, SAIDO~\cite{saido}, DECODE~\cite{decode}, and EvoKnow~\cite{evoknow}), depending on the mechanism that they utilized to mitigate the cross-task interference.

\begin{figure}[!t]
	\centering
	\includegraphics[width=1.0\columnwidth]{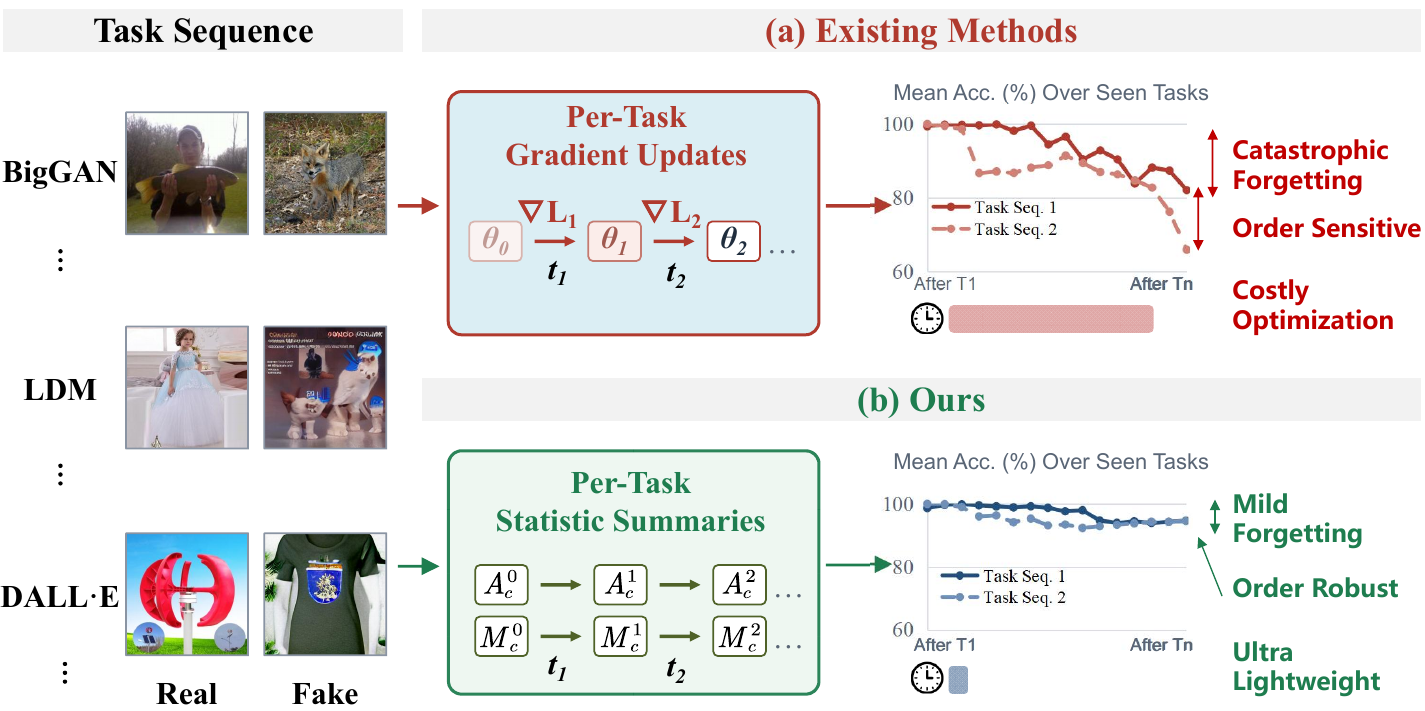}
	\caption{The motivation of our proposed method. We replace per-task gradient updates with per-class statistic (i.e., feature sum $A$ and 2${nd}$ moment sum $M$) summaries, simultaneously addressing the drawbacks, i.e., catastrophic forgetting and costly per-task optimization, of existing works.}
	\label{motivation}
\end{figure}

However, two critical limitations still need to be addressed, as illustrated in Fig.~\ref{motivation}. First, existing methods commonly adopt per-task gradient updates, resulting in catastrophic forgetting and sensitivity to the order of tasks. For example, reordering the tasks can obviously shift the performance, as illustrated in Fig.~\ref{motivation}(a). Second, each new task may demand another round of optimization and hyperparameter tuning, meaning that the training cost accumulates as the task grows, leading to poor scalability in practical scenarios.

\begin{figure*}[ht]
	\centering
	\includegraphics[scale=0.95]{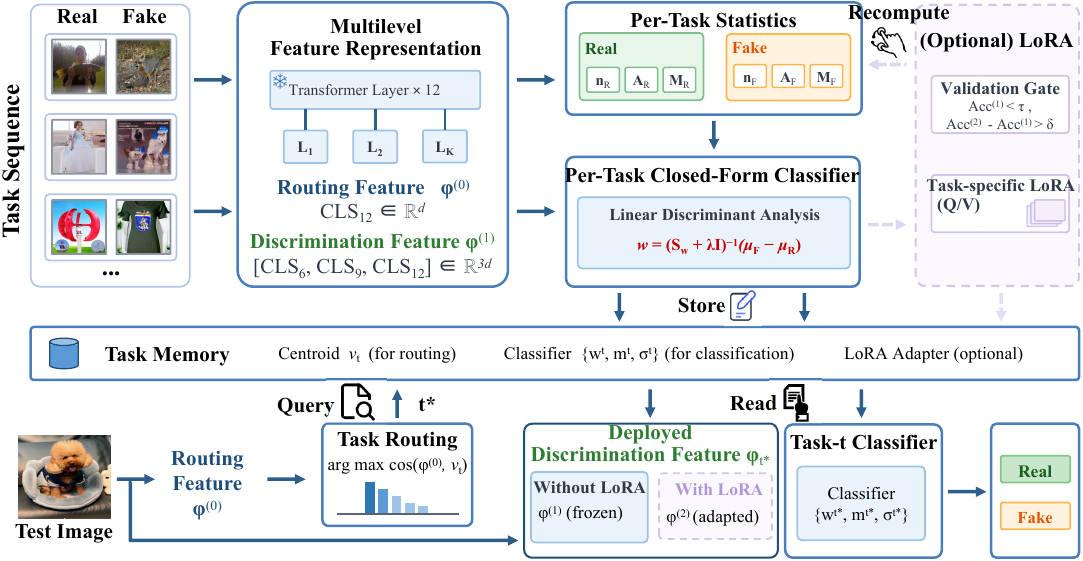}
	\caption{The framework of our proposed method. Each task is fitted in closed form from multilayer statistics. Meanwhile, a validation-gated LoRA branch adapts only the rare tasks that the frozen feature fails to separate. At inference, a test image is routed to its task and scored by the stored classifier.}
	\label{framework}
\end{figure*}

To address the aforementioned shortcomings, we propose a statistics-driven framework, i.e., Multilayer Order-robust STatistics (MOST), tailored for continual detection of AI-generated images. Specifically, to endow the detector with order robustness, we summarize per-class statistic (i.e., the feature sum and the second-moment sum), compute and store the closed-form classifier for each task. Moreover, when the statistic cannot separate the classes of a new task, we apply gradient updates via Low-Rank Adaptation (LoRA \cite{lora}) to that task alone and keep it only if the performance on validation subset improves. Overall, the main contributions are as follows:

\begin{itemize}
	\item We propose a closed-form classification framework via multilayer feature to achieve order-robust and exemplar-free detection over generators.
	\item We avoid routine per-task gradient optimization and selectively activate lightweight adaptation only when the frozen statistics fail, thereby enhancing the practical applicability.
	\item Experimental results on benchmarks demonstrate that our approach notably outperforms existing methods in terms of accuracy and training cost with near-zero forgetting.
\end{itemize}

\section{Proposed Method}
The overall structure of our proposed method is illustrated in Fig.~\ref{framework}, which integrates multilevel feature extraction, per-task statistic summary, per-task closed-form classification, and validation-gated LoRA adaptation into a unified framework.

\subsection{Multilevel Feature Representation}
It is well known that the final-layer feature of CLIP~\cite{clip} contains domain-specific information while intermediate-layer feature retains forensic cues that better separate real from fake images~\cite{repen}. Hence, we adopt final-layer feature for task routing and intermediate-layer feature for classification.

\begin{table*}[!t]
	\caption{Evaluation results on the CDDB-Hard and our constructed GenMix-16 benchmarks. $^{\dagger}$: literature value obtained on the fused testset of all seen tasks, higher than our task-conditional AA adopted in this paper. Best in \textbf{bold}, second best \underline{underlined}.}
	\centering
	\setlength{\tabcolsep}{5pt}
	\begin{tabular}{c|c|cc|ccc|cc}
		\hline
		\multirow{2}{*}{\textbf{Category}} & \multirow{2}{*}{\textbf{Method}} & \multirow{2}{*}{\textbf{Venue}} & \multirow{2}{*}{\textbf{Backbone}} & \multicolumn{3}{c|}{\textbf{CDDB-Hard}} & \multicolumn{2}{c}{\textbf{GenMix-16}}\\
		 &  &  &  &
		\textbf{AA (Literature)} & \textbf{AA (Ours)} & \textbf{AF} &
		\textbf{AA} & \textbf{AF}\\
		\hline
		\multirow{2}{*}{Regularization or Distillation} & EWC \cite{ewc} & PNAS 2017 & ViT-B/16 & 50.59 & 49.04 & $-20.99$ &  49.92 & $-10.64$\\
		& LwF \cite{lwf} & TPAMI 2018 & ViT-B/16 & 60.94 & 71.30 & $-2.58$ &  78.29 & $-4.46$\\
		\hline
		\multirow{3}{*}{Exemplar or Latent Replay} & iCaRL \cite{icarl} & CVPR 2017 & ResNet-18 & 81.16 & 80.59 & \underline{$+0.58$} & 89.95 & $-4.36$\\
		& LUCIR \cite{lucir} & CVPR 2019 & ResNet-18 & 83.42 & 82.00 & $-1.51$ & 76.87 & $-5.69$\\
		& LRCIL \cite{lrcil} & IROS 2020 & ViT-B/16 & 76.39 & 77.13 & $\mathbf{+10.31}$ & 81.45 & $-0.56$\\
		\hline
		\multirow{1}{*}{Dynamic Token Expansion} & DyTox \cite{dytox} & CVPR 2022 & ViT-S/16 & 88.84 & 88.36 & $-7.35$ & 53.84 & $-30.11$\\
		\hline
		\multirow{7}{*}{Prompt or Adapter Tuning} & L2P \cite{l2p} & CVPR 2022 & ViT-B/16 & 61.28 & 76.40 & $-16.59$ &  86.41 & $-12.41$\\
		& S-liPrompts \cite{sprompts} & NeurIPS 2022 & ViT-B/16 & 88.65 & 84.75 & $-0.36$ &  90.15 & $-1.22$\\
		& MoP-CLIP \cite{mopclip} & WACV 2024 & ViT-B/16 & 88.54 & 84.10 & $-0.22$ &  91.46 & $-0.70$\\
		& Prompt2Guard \cite{p2g} & ICPR 2024 & ViT-B/16 & 90.28 & \underline{89.07} & $+0.41$ & 82.29 & $-3.08$\\
		& CP-Prompt \cite{cpprompt} & ACMMM 2024 & ViT-B/16 & $93.65$$^{\dagger}$ & 87.23 & $-0.35$ &  \underline{91.81} & \underline{$-0.45$}\\
		& HEDP \cite{hedp} & ICML 2026 & ViT-B/16 & $\underline{93.72}$$^{\dagger}$ & 85.81 & $-0.84$ &  90.43 & $-1.01$\\
		& BPG \cite{bpg} & arXiv 2026 & ViT-B/16 & $\mathbf{93.91}$$^{\dagger}$ & 86.94 & $-0.22$ &  89.06 & $\mathbf{+2.83}$\\
		\hline
		\multirow{1}{*}{Statistics} & \textbf{MOST} (ours) & -- & ViT-B/16 & -- & $\mathbf{93.43}$ & $-0.13$ & $\mathbf{96.54}$ & $-0.48$\\
		\hline
	\end{tabular}
	\label{main_sota}
\end{table*}

Given the labeled data $\mathcal D_t$ of task $t$, with classes $c\in\{R,F\}$ and frozen CLIP parameters $\theta_0$, our approach assigns the two frozen features complementary roles. The \textbf{routing feature} is the final-layer (e.g., $L{=}12$ for ViT-B/16) CLS feature, which can be formulated as follows:
\begin{equation}
	\phi^{(0)}(x)=h^{(L)}_{\rm cls}(x;\theta_0)\in\mathbb R^{d_0}.
\end{equation}
The \textbf{discrimination feature} concatenates the CLS feature of $K$ intermediate layers, which can be defined as follows:
\begin{equation}
	\phi^{(1)}(x)=\big[h^{(\ell_1)}_{\rm cls}(x;\theta_0),\ldots,h^{(\ell_K)}_{\rm cls}(x;\theta_0)\big]\in\mathbb R^{d_1},
\end{equation}
where $d_1=Kd_0$ (e.g., $d_0{=}768$ for ViT-B/16). 

\subsection{Per-Task Statistic Summary}
Given the discrimination feature $\phi^{(1)}(x)$ of image $x$, the class-$c$ (i.e.,  $c\in\{R, F\}$) statistics can be defined as follows:
\begin{equation}
	n_c^t=\sum_{x\in\mathcal{D}_{t,c}}1, \ \mathbf{A}_c^t=\sum_{x\in\mathcal{D}_{t,c}}\phi^{(1)}(x),
\end{equation}
\begin{equation}
	\mathbf{M}_c^t=\sum_{x\in\mathcal{D}_{t,c}}\phi^{(1)}(x)\phi^{(1)}(x)^\top,
\end{equation}
where $\mathcal{D}_{t,c}$ denotes the class-$c$ subset of task $t$.

Subsequently, we model the distribution of each class-$c$ by a Gaussian, whose mean $\mu_c^t$, covariance $\mathbf{S}_c^t$ and pooled within-class covariance $\mathbf{S}_w^t$ can be derived from the statistic:
\begin{equation}
	\mu_c^t=\mathbf{A}_c^t/n_c^t, \ \mathbf{S}_c^t=\frac{\mathbf{M}_c^t-\mathbf{A}_c^t{\mathbf{A}_c^t}^\top/n_c^t}{n_c^t-1},
\end{equation}
\begin{equation}
	\mathbf{S}_w^t=\sum_c \frac{n_c^t-1}{N^t-2} \mathbf{S}_c^t,
\end{equation}
where $N^t=\sum_c n_c^t$ denotes the total number of training samples at task $t$. Each $\mathbf{S}_c^t$ is estimated with Ledoit--Wolf shrinkage~\cite{lw}, which keeps the $d_1$-dimensional covariance well-conditioned under a few hundred samples per class.

\subsection{Per-Task Closed-Form Classifier}
Under the shared-covariance Gaussian assumption with equal class priors, the Bayes rule of the two Gaussians (i.e., real and fake) reduces to Fisher's linear discriminant, fitted in closed form at each task:
\begin{equation}
	\mathbf{w}^t=(\mathbf{S}_w^t+\lambda^t \mathbf{I})^{-1}
	(\mu_{F}^t-\mu_{R}^t),
\end{equation}
\begin{equation}
	m^t=\frac{1}{2}{\mathbf{w}^t}^\top(\mu_F^t+\mu_R^t),
\end{equation}
\begin{equation}
	\sigma^t=\sqrt{{\mathbf w^t}^\top(\mathbf S_F^t+\mathbf S_R^t)\mathbf w^t},
\end{equation}

\begin{equation}
	\hat y^t=\mathbb{I}\{({\mathbf{w}^t}^\top\phi^{(1)}(x)-m^t)/\sigma^t>0\},
\end{equation}
where $\lambda^t$ uses trace-relative scaling, $m^t$ is the midpoint of the projected class means, and $\sigma^t$ is the within-class dispersion of the projection that provides a task-specific scale. The classifier yields the regularized batch Fisher discriminant at task $t$.

Different from the traditional continual detectors, our approach computes and stores the closed-form classifier (i.e., $\mathbf{w}^t$, $m^t$, and $\sigma^t$). This update-free mechanism alleviates the problem of forgetting and per-task optimization cost, thereby enhancing the stability and efficiency in realistic scenarios.

\subsection{Validation-Gated LoRA Adaptation}
However, for the rare tasks that discrimination feature fails to separate, we adopt LoRA on certain layers of the encoder with hyperparameters rank $r$ and scaling $\alpha$, which can be formulated as follows:
\begin{equation}
	\mathbf W_t=\mathbf W_0+\frac{\alpha}{r}\mathbf B_t\mathbf A_t,\ \
	\mathrm{rank}(\mathbf B_t\mathbf A_t)\le r,
\end{equation}
\begin{equation}
	\Delta\theta_t=\{\mathbf B_t,\mathbf A_t\}, \ \theta_t=\theta_0+\Delta\theta_t,
\end{equation}
\begin{equation}
	\phi^{(2)}(x)=[h^{(\ell_1)}_{\rm cls}(x;\theta_t),\ldots,h^{(\ell_K)}_{\rm cls}(x;\theta_t)],
\end{equation}
where $\mathbf A_t$ and $\mathbf B_t$ are low-rank factors. It is trained in an alternating fashion: at each epoch, the classifier $(\mathbf w^t, m^t, \sigma^t)$ is first refit and then held fixed, while the LoRA factors descend along a logistic loss $\log\big(1{+}e^{-\tilde y\, s_t(x)}\big)$, where $s_t(x)=({\mathbf w^t}^\top\phi^{(2)}(x)-m^t)/\sigma^t$, $\tilde y{=}{+}1$ for fake and $-1$ for real.

Subsequently, the \textbf{deployed discrimination feature} is formulated as follows:
\begin{equation}
	\phi_t(x)=
	\begin{cases}
		\phi^{(2)}(x), & \mathrm{Acc}_t^{(1)} < \tau \ \land\ \Delta{Acc} > \delta,\\
		\phi^{(1)}(x), & \mathrm{otherwise}.
	\end{cases}
\end{equation}
\begin{equation}
	\Delta{Acc} = \mathrm{Acc}_t^{(2)} - \mathrm{Acc}_t^{(1)},
\end{equation}
where $\mathrm{Acc}_t^{(1)}$ and $\mathrm{Acc}_t^{(2)}$ denote the accuracy of task $t$ before and after adaptation. The two conditions act in sequence, i.e., a candidate LoRA is trained only when $\mathrm{Acc}_t^{(1)}<\tau$. After training, the per-task statistics and closed-form classifier are recomputed on $\phi^{(2)}$, and the recomputed pair jointly replaces the frozen one only if $\Delta Acc>\delta$. Note that $\mathrm{Acc}_t^{(2)}$ is measured with the recomputed classifier, so the deployed discrimination feature and classifier always form a matched pair. 

\subsection{Inference}
At testing stage, the frozen encoder first extracts both the routing feature $\phi^{(0)}(x)$ and the frozen discrimination feature $\phi^{(1)}(x)$. Then it is labeled with its most similar task, i.e., task routing, which can be formulated as follows:
\begin{equation}
	t^{*}=\arg\max_t \cos\bigl(\phi^{(0)}(x), \mathbf v^t\bigr),
\end{equation}
where $\mathbf v^t$ is centroid of task $t$ with the definition as follows:
\begin{equation}
	\mathbf v^t = \frac{\sum_{x\in\mathcal{D}_{t}}\phi^{(0)}(x)}{|\mathcal D_t|}.
\end{equation}
Subsequently, we compute the final score $z$ on the routed task $t^{*}$, which can be formulated as follows:
\begin{equation}
	z(x)=\mathbb{I}\{({\mathbf w^{t^{*}}}^{\top}\phi_{t^{*}}(x)-m^{t^{*}})/\sigma^{t^{*}}>0\},
\end{equation}
where $\mathbf{w}^{t^{*}}$, $m^{t^{*}}$, and $\sigma^{t^{*}}$ are the stored classifier of task $t^{*}$. For a task with an admitted LoRA, $\phi_{t^{*}}(x)=\phi^{(2)}(x)$ is recomputed with the adapted encoder $\theta_{t^{*}}$, otherwise it is the frozen $\phi^{(1)}(x)$ from the first pass.

\section{Experiments}
\subsection{Experimental Setup}
\textbf{Datasets:} We conduct extensive experiments on two benchmarks. \textbf{CDDB-Hard} \cite{cddb} follows the official split with five tasks (i.e., GauGAN, BigGAN, WildDeepfake, WhichFaceReal, SAN). This split is much more difficult than CDDB-Easy and CDDB-Long as it contains more challenging tasks. 

To evaluate on diffusion models and autoregressive models beyond the GAN-centric tasks of CDDB-Hard, we curate a benchmark, i.e., \textbf{GenMix-16}, from CNNDetection \cite{cnndet} and UniFake \cite{ufd}, a sequence of 16 generator configurations covering three GANs (BigGAN, GauGAN, StarGAN), seven diffusion configurations (Guided Diffusion, three LDM samplers, and three GLIDE samplers), one autoregressive model (DALL\textperiodcentered E mini), and five other manipulations (Deepfake, SeeingDark, SAN, CRN, and IMLE). To save computation resources, each task contains 200 images per class and is evaluated on 200 disjoint samples per class.

\textbf{Baselines and Metrics:} In Table~\ref{main_sota}, 13 continual detectors are compared, covering the 4 categories of existing works. Following \cite{cddb}, let $B_{i,j}$ denote the test accuracy on task $i$ measured after training task $j$. We report the average accuracy $\mathrm{AA}=\frac{1}{T}\sum_{i=1}^{T}B_{i,T}$, and the average forgetting $\mathrm{AF}=\frac{1}{T-1}\sum_{i=1}^{T-1}\mathrm{BWT}_i$, where $\mathrm{BWT}_i=\frac{1}{T-i}\sum_{j=i+1}^{T}\bigl(B_{i,j}-B_{i,i}\bigr)$, to demonstrate the overall performance of all methods.

\textbf{Implementation Details:} We utilize the frozen CLIP ViT-B/16 at $224\times224$ input resolution. For multilevel feature representation, $\phi^{(0)}$ is the final-layer CLS feature (i.e.,  $d_0{=}768$) and $\phi^{(1)}$ concatenates the CLS features of layers $\{6,9,12\}$ (i.e., $d_1{=}2304$). The LoRA adapts the query and value projections of layers 6--11 with $r=8$ and $\alpha=16$, trained for 50 epochs with learning rate $10^{-4}$. We reserve a stratified $15\%$ training samples of each task as the validation set for gating, and set up $\tau=0.98$ and $\delta=0.03$. For per-task closed-form classifier, we set up $\lambda^t=10^{-4}\,\mathrm{tr}(\mathbf S_w^t)/d_1$ and store only $(\mathbf w^t, m^t, \sigma^t)$ ($\approx$9\,KB) and centroid $\mathbf v^t$ ($\approx$3\,KB), no raw images are retained. All results of ours are averaged over three random seeds.

\subsection{Analysis of Experimental Results}
\textbf{Accuracy and Forgetting:} As illustrated in Table~\ref{main_sota}, our proposed approach leads all 13 detectors in Average Accuracy (AA) on both benchmarks. On CDDB-Hard, it reaches $93.43\%$, $+4.4\%$ over Prompt2Guard (i.e., $89.07\%$), with near-zero forgetting (i.e., AF $-0.13\%$). On GenMix-16, it leads the best detector CP-Prompt by $+4.7\%$ (i.e., $96.54\%$ vs.\ $91.81\%$) with mild forgetting (i.e., AF $-0.48\%$). With oracle task identity, the AA rises by only $0.37\%$ on CDDB-Hard (i.e., $93.03\%$ vs.\ $92.66\%$ of the frozen classifiers), indicating that task routing is not the bottleneck.

\begin{figure}[!t]
	\centering
	\includegraphics[width=0.92\columnwidth]{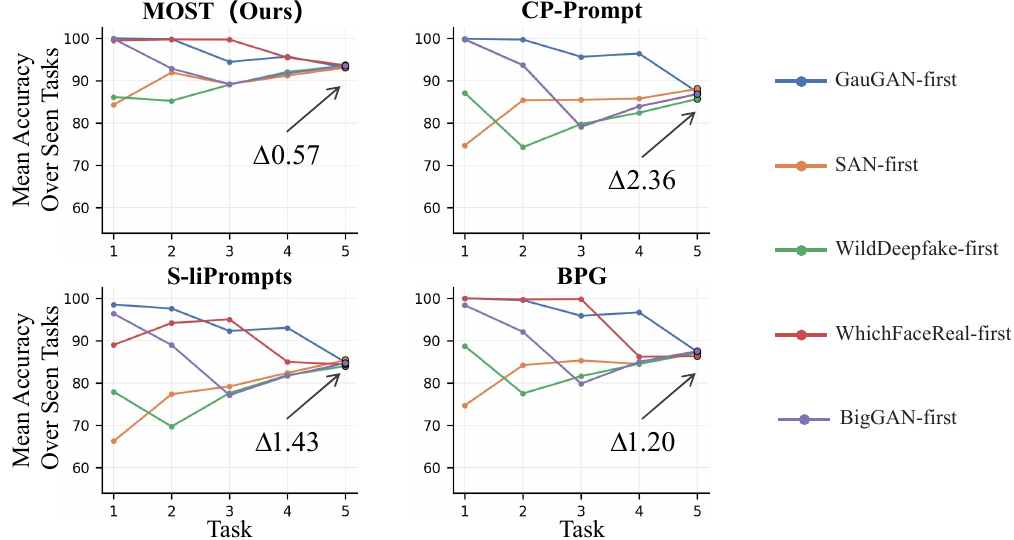}
	\caption{Order robustness on CDDB-Hard. The same five tasks arrive in five different orders, i.e., one curve per order, shared colors across panels.}
	\label{order_robust}
\end{figure}

\begin{figure}[!t]
	\centering
	\includegraphics[width=0.92\columnwidth]{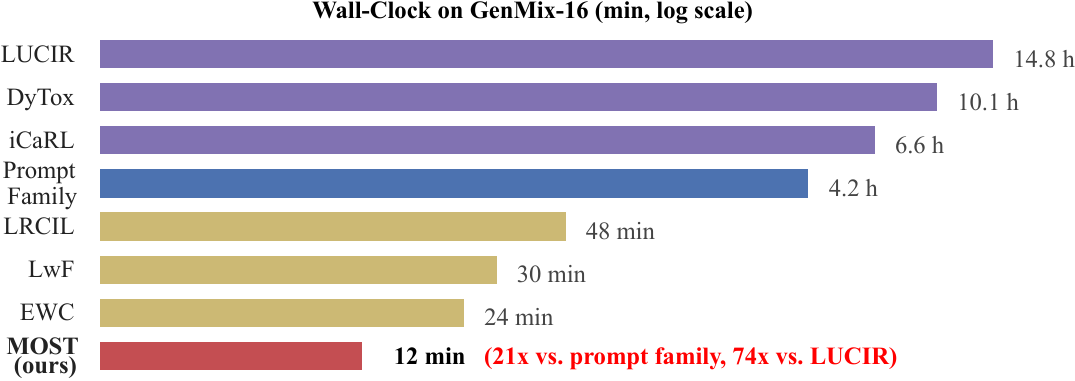}
	\caption{Training wall-clock on GenMix-16 benchmark. Each method is trained in a single run on one dedicated GPU of the same server.}
	\label{time}
\end{figure}

\textbf{Order Robustness:} As illustrated in Fig.~\ref{order_robust}, each curve plots the mean accuracy over the seen tasks, and its terminal point is the average accuracy (AA). To evaluate the order robustness, we utilize $\Delta$ to mark the spread (i.e., max$-$min) of the five terminal AAs. Our approach yields $\Delta{=}0.57\%$, in that the five curves almost coincide at the end of the task, as most classifiers are fitted in closed form on their task and rare tasks activate the gradient updates. In contrast, the baselines fan out under the same five orders, e.g., $\Delta{=}2.36\%$ for CP-Prompt.

\textbf{Training and Storage Efficiency:} For training efficiency, our approach finishes the GenMix-16 in $\approx$12\,min (Fig.~\ref{time}). It is $21\times$ faster than the mean of prompt-family (i.e., L2P, S-liPrompts, MoP-CLIP, Prompt2Guard, CP-Prompt, HEDP and BPG), and $74\times$ faster than LUCIR. For storage efficiency, we store the closed-form classifier and the centroid of each task with the cost of $\approx$12\,KB. Furthermore, if LoRA branch is activated by the task, it merely takes $\approx$0.6\,MB to store the parameters. In contrast, iCaRL and LUCIR carry a 1500-image exemplar buffer (tens to hundreds of MB), and the prompt family stores only KB-scale prompt pools but still requires gradient training at every task.

\begin{table}[!t]
	\caption{The ablation of backbone and multilevel feature representation on CDDB-Hard.}
	\centering
	\begin{tabular}{l|cc|c}
		\hline
		\textbf{Backbone (dim)} & \textbf{LoRA} & \textbf{ML} & \textbf{AA}\\
		\hline
		ResNet-18, ImageNet (512) & -- & -- & 67.20\\
		ResNet-50, ImageNet (2048) & -- & -- & 70.22\\
		ResNet-50, CLIP (1024) & -- & -- & 83.88\\
		\hline
		ViT-S/16, ImageNet (1152) & \checkmark & \checkmark & 80.75\\
		\hline
		ViT-B/16, CLIP (768) & $\times$ & $\times$ & 87.92\\
		ViT-B/16, CLIP (768) & \checkmark & $\times$ & 89.29\\
		ViT-B/16, CLIP (2304) & $\times$ & \checkmark & 92.66\\
		ViT-B/16, CLIP (2304) & \checkmark & \checkmark & 93.43\\
		\hline
		ViT-L/14, CLIP (3072) & \checkmark & \checkmark & \textbf{94.40}\\
		\hline
	\end{tabular}
	\label{backbone}
\end{table}

\textbf{Ablation Studies:} From Table~\ref{backbone}, we observe that on the same ResNet-50, replacing ImageNet supervision with CLIP pretraining lifts the accuracy by $13.66\%$ on CDDB-Hard (i.e., $70.22\%$ vs.\ $83.88\%$). Besides, scaling the ViT from ViT-B/16 to ViT-L/14 yields $+0.97\%$ on CDDB-Hard (i.e., $93.43\%$ vs.\ $94.40\%$). We adopt ViT-B/16 as the default for the balance of accuracy and computation cost. To evaluate the contribution of multilevel feature representation, we utilize $\phi^{(0)}$ for both routing and classification, observing significant performance degradation on CDDB-Hard (i.e., $89.29\%$ vs.\ $93.43\%$).

\textbf{Hyperparameter:} For rank $r$, the average accuracy is flat across $r\in\{4,8,16\}$ on CDDB-Hard while the storage of LoRA's parameter grows linearly, so $r{=}8$ is selected. The performance is also flat across $\lambda^t\in[10^{-5},10^{-3}]$, so $\lambda=10^{-4}$ is selected. The validation gate is also stable, in that only \emph{WildDeepfake} triggers across $\tau\in[0.95,1.0)$, and any $\delta\in(0.027,0.036)$ admits the same set of LoRA candidates, so we set $\tau{=}0.98$ and $\delta{=}0.03$ for all benchmarks.

\section{Conclusion}
In this letter, we replace routine per-task gradient updates with closed-form classifiers fitted from the statistics of each task's deployed features, and admit gradients only through the validation gate. In the future, we will extend the detection to more modalities of AI-generated content.


\begin{thebibliography}{23}
\bibitem{ewc} J. Kirkpatrick et al., ``Overcoming catastrophic forgetting in neural networks,'' {\em Proc. Natl. Acad. Sci. U.S.A.}, vol. 114, no. 13, pp. 3521--3526, Mar. 2017.

\bibitem{lwf} Z. Li and D. Hoiem, ``Learning without forgetting,'' {\em IEEE Trans. Pattern Anal. Mach. Intell.}, vol. 40, no. 12, pp. 2935--2947, Dec. 2018.

\bibitem{icarl} S.-A. Rebuffi, A. Kolesnikov, G. Sperl, and C. H. Lampert, ``iCaRL: Incremental classifier and representation learning,'' in {\em Proc. CVPR}, Honolulu, HI, USA, 2017, pp. 2001--2010.

\bibitem{lucir} S. Hou, X. Pan, C. C. Loy, Z. Wang, and D. Lin, ``Learning a unified classifier incrementally via rebalancing,'' in {\em Proc. CVPR}, Long Beach, CA, USA, 2019, pp. 831--839.

\bibitem{lrcil} L. Pellegrini et al., ``Latent replay for real-time continual learning,'' in \emph{Proc. IROS}, Virtual, 2020.

\bibitem{dytox} A. Douillard, A. Ram\'e, G. Couairon, and M. Cord, ``DyTox: Transformers for continual learning with dynamic token expansion,'' in {\em Proc. CVPR}, New Orleans, LA, USA, 2022, pp. 9285--9295.

\bibitem{l2p} Z. Wang et al., ``Learning to prompt for continual learning,'' in {\em Proc. CVPR}, New Orleans, LA, USA, 2022, pp. 139--149.

\bibitem{sprompts} Y. Wang, Z. Huang, and X. Hong, ``S-Prompts learning with pre-trained transformers: An Occam's razor for domain incremental learning,'' in {\em Proc. NeurIPS}, New Orleans, LA, USA, vol. 35, 2022, pp. 5682--5695.

\bibitem{mopclip} J. Nicolas, F. Chiaroni, I. Ziko, O. Ahmad, C. Desrosiers, and J. Dolz, ``MoP-CLIP: A mixture of prompt-tuned CLIP models for domain incremental learning,'' in {\em Proc. WACV}, Waikoloa, HI, USA, 2024, pp. 1751--1761.

\bibitem{p2g} F. Laiti, B. Liberatori, T. De Min, and E. Ricci, ``Conditioned prompt-optimization for continual deepfake detection,'' in {\em Proc. ICPR}, Kolkata, India, 2024, pp. 64--79.

\bibitem{cpprompt} Y. Feng et al., ``CP-Prompt: Composition-based cross-modal prompting for domain-incremental continual learning,'' in {\em Proc. ACM Int. Conf. Multimedia}, Melbourne, Australia, 2024, pp. 2729--2738.

\bibitem{hedp} Y. Feng et al., ``HEDP: A hybrid energy-distance prompt-based framework for domain incremental learning,'' in {\em Proc. ICML}, Seoul, South Korea, vol. 306, 2026, pp. 30426--30438.

\bibitem{bpg} Q. Wang et al., ``BPG: Balancing plasticity and generalization for domain incremental learning,'' arXiv:2608.10804, 2026.

\bibitem{saido} Y. Hu, Y. Cheng, Y. Zhang, Y. Xie, and Z. Yin, ``SAIDO: Generalizable detection of AI-generated images via scene-aware and importance-guided dynamic optimization in continual learning,'' in {\em Proc. IEEE/CVF Conf. Comput. Vis. Pattern Recognit. (CVPR)}, 2026, pp. 3876--3886.

\bibitem{decode} Z. Cai et al., ``DECODE: Tackling representation and decision degradation in continual AI-generated image detection,'' arXiv:2607.27882, 2026.

\bibitem{evoknow} Z. Peng, W. Jin, Y. Ge, S. Xia, J. Li, and X. Tang, ``EvoKnow: Continual knowledge evolution for AI-generated image detection,'' arXiv:2610.11381, 2026.

\bibitem{lora} E. Hu et al., ``LoRA: Low-rank adaptation of large language models,'' in \emph{Proc. ICLR}, Virtual, 2022.

\bibitem{clip} A. Radford et al., ``Learning transferable visual models from natural language supervision,'' in \emph{Proc. ICML}, Virtual, 2021.

\bibitem{repen} C. Koutlis and S. Papadopoulos, ``Leveraging representations from intermediate encoder-blocks for synthetic image detection,'' in \emph{Proc. ECCV}, Milan, Italy, 2024.

\bibitem{lw} O. Ledoit and M. Wolf, ``A well-conditioned estimator for large-dimensional covariance matrices,'' {\em J. Multivariate Anal.}, vol. 88, no. 2, pp. 365--411, Feb. 2004.

\bibitem{cddb} C. Li et al., ``A continual deepfake detection benchmark: Dataset, methods, and essentials,'' in \emph{Proc. WACV}, Waikoloa, HI, USA, 2023.

\bibitem{cnndet} S.-Y. Wang, O. Wang, R. Zhang, A. Owens, and A. A. Efros, ``CNN-generated images are surprisingly easy to spot\ldots for now,'' in \emph{Proc. CVPR Workshops}, Virtual, 2020.

\bibitem{ufd} U. Ojha, Y. Li, and Y. J. Lee, ``Towards universal fake image detectors that generalize across generative models,'' in \emph{Proc. CVPR}, Vancouver, BC, Canada, 2023.
\end{thebibliography}
\end{document}